\documentclass[lettersize,journal]{IEEEtran}
\usepackage{amsmath,amsfonts}
\usepackage{algorithmic}
\usepackage{algorithm}
\usepackage{array}
\usepackage[caption=false,font=normalsize,labelfont=sf,textfont=sf]{subfig}
\usepackage{textcomp}
\usepackage{stfloats}
\usepackage{url}
\usepackage{verbatim}
\usepackage{graphicx}
\usepackage{cite}
\usepackage{booktabs}
\usepackage{float} 
\usepackage{listings}
\usepackage{xcolor}
\usepackage{placeins}
\begin{document}
\setlength{\textfloatsep}{8pt plus 1pt minus 2pt}
\setlength{\dbltextfloatsep}{8pt plus 1pt minus 2pt}
\title{Online Motion Similarity Assessment of Robot-Guided Arm Imitation for Children with Autism Spectrum Disorder}

\author{
Ali Ashary,~\IEEEmembership{Student Member,~IEEE},
Jordan Dowdy,~\IEEEmembership{Student Member,~IEEE},
Payman SharafianArdakani,~\IEEEmembership{Student Member,~IEEE},
Andrew Frye,
Madan M. Rayguru,
and Dan O. Popa,~\IEEEmembership{Senior Member,~IEEE}%
\thanks{This work was supported by the National Science Foundation
under Grant 1838808.}
 \thanks{The authors are with the Louisville Automation and Robotics
 Research Institute (LARRI), University of Louisville, Louisville,
 KY, USA.}
 \thanks{Corresponding author: Ali Ashary
 (e-mail: ali.ashary@louisville.edu).}
}

\maketitle

\begin{abstract}
Objective quantitative assessment of motion imitation is important for robot-guided motor interaction, particularly in applications involving children with Autism Spectrum Disorder (ASD). Dynamic Time Warping (DTW) is a dynamic programming approach that has long been used to compare the shape of two signals acquired without temporal alignment. This paper formulates and evaluates two upper-limb representations of Segment-based Online Dynamic Time Warping (SODTW): a weighted multi-joint Joint-Space SODTW (JS-SODTW) and a Cartesian-Space SODTW (CS-SODTW) based on normalized shoulder-to-hand trajectories. Unlike JS-SODTW, the Cartesian formulation does not require direct human--robot joint-coordinate correspondence. Both formulations were implemented online and evaluated in a study of 40 participants (30 neurotypical and 10 with ASD) imitating four arm movements demonstrated by a humanoid robot. All eight prespecified ASD-versus-neurotypical comparisons remained significant after Holm correction, with Hedges' $g$ ranging from 1.99 to 6.48. Exploratory logistic regression, SHAP, and PCA analyses further demonstrated strong cohort-associated structure in both representations. These results support JS-SODTW and CS-SODTW as online measures for quantitative assessment of robot-guided upper-limb imitation and motivate validation in larger, independent cohorts.
\end{abstract}

\begin{IEEEkeywords}
Dynamic Time Warping, Human--Robot Interaction, Motion Imitation, Motion Assessment, Socially Assistive Robotics, Autism Spectrum Disorder
\end{IEEEkeywords}
\vspace{-0.8\baselineskip}
\section{Introduction}
\IEEEPARstart{I}{mitation} is a fundamental mechanism for acquiring new skills and social norms, and the ability to imitate plays a pivotal role in early childhood development. Children with Autism Spectrum Disorder (ASD) often exhibit significant challenges in imitation, which can impede their social, communicative, and cognitive development \cite{williams2004systematic, Vivanti2014,mostofsky2011altered}. Socially Assistive Robots (SARs) have emerged as a promising intervention tool, because their repeatable and predictable nature can reduce anxiety and increase engagement in children with ASD\cite{pennisi2016autism,kouroupa2022robots}. By providing consistent and repeatable demonstrations, SARs can create an ideal environment for practicing imitation skills\cite{ANZALONE201942}.

However, a critical challenge remains in objectively quantifying the effectiveness of these interactions in real-time\cite{Wainer2014,Vagnetti2024}. Traditional assessments of imitation often rely on qualitative observations, which can be subjective and inconsistent \cite{survey}, while conventional Dynamic Time Warping (DTW) is commonly applied to complete recorded trajectories rather than continuously streamed cyclic motion \cite{Rakthanmanon2012}. This creates a bottleneck for developing truly interactive robots that can intelligently adapt their behavior—such as modifying motion speed or trajectory repertoire—based on the subject's live performance.

To address this challenge, we formulate and evaluate two upper-limb representations of Segment-based Online Dynamic Time Warping (SODTW) \cite{9562110}: a weighted multi-joint Joint-Space formulation (JS-SODTW) and a normalized shoulder-to-hand Cartesian-Space formulation (CS-SODTW). JS-SODTW compares corresponding arm-joint trajectories,
whereas CS-SODTW compares normalized shoulder-to-hand trajectories and therefore avoids direct human--robot joint-coordinate correspondence. Both formulations were implemented online and evaluated in a
40-participant robot-guided imitation study involving four upper-limb movements. Our study evaluates quantitative motion-imitation differences between participant cohorts rather than diagnostic performance.
\vspace{-0.5\baselineskip}
\section{Related Work and Contributions}
\subsection{Related Work}

Objective kinematic assessment has become increasingly important in rehabilitation engineering as a complement to observational and clinical evaluation. The KIMORE dataset established an RGB-D and skeleton-based benchmark linking rehabilitation movements with clinical scores \cite{Capecci2019KIMORE}, while subsequent studies have developed deep, graph-based, and contrastive approaches for automated movement-quality assessment \cite{Liao2020,Yao2023,Kuang2025}. Recent work has further shown that positional and angular skeletal representations can provide complementary information for rehabilitation exercise assessment \cite{Kuang2025}. Related upper-limb studies have also demonstrated that endpoint kinematics and underlying multi-joint coordination characterize different aspects of motor performance \cite{Laczko2017}. These studies primarily address whole-sequence or learned performance scoring, whereas the present work focuses on transparent, reference-based temporal similarity computed online during robot-guided imitation.

Dynamic Time Warping (DTW) is widely used for reference-based waveform comparison because it accommodates differences in execution timing \cite{berndt1994using}. DTW has been applied to structured human-motion analysis, including gait \cite{lee2019application}, physical-therapy exercise assessment using wearable sensors \cite{Yurtman2014}, and Kinect-based rehabilitation exercise evaluation \cite{Yu2019}. Conventional DTW is commonly applied to complete recorded trajectories, whereas online variants extend temporal alignment to incomplete or streamed observations. Segment-based Online Dynamic Time Warping (SODTW) was introduced specifically for online motion-similarity measurement during human--robot imitation of the elbow joint \cite{9562110}. More recently, online and open-ended DTW formulations have also been applied to real-time human-progress estimation in collaborative robotics \cite{DeLazzari2025}. These approaches differ from pointwise error measures and learned movement-quality models because they explicitly perform nonlinear temporal alignment between a reference trajectory and an observed motion.

Robot-guided motor tasks provide repeatable reference movements for quantitative assessment of human performance. Socially assistive and rehabilitation systems have used robotic or virtual demonstrations to support structured motor practice and movement assessment \cite{8792110,8694008}. Recent TNSRE work has also demonstrated robot-mediated upper-limb assessment using kinematic measures such as range of motion, reaction time, compensatory motion, and movement smoothness \cite{GomezCorrea2026}. In our previous work, SODTW-based motion-similarity feedback was incorporated into the MIRA framework for adaptive multi-joint robot-assisted imitation \cite{technologies12080135}. That work demonstrated the use of SODTW within a closed-loop adaptive framework, whereas the present study focuses specifically on motion assessment by explicitly formulating and evaluating joint-space and normalized shoulder-to-hand Cartesian SODTW representations under the same online imitation protocol.

The choice of movement representation is particularly important in multi-joint assessment. Joint-space descriptions retain articulation-specific information and directly characterize how individual joints contribute to a movement, whereas endpoint-centered or Cartesian representations characterize the resulting geometric motion of the limb. Descriptor-based approaches have similarly used inter-joint relationships to characterize human-motion coordination \cite{7815304}, and recent rehabilitation-assessment work has shown that angular and positional skeletal representations can contain complementary information \cite{Kuang2025}. Motivated by this distinction, the present work evaluates both a weighted multi-joint JS-SODTW formulation and a normalized shoulder-to-hand CS-SODTW formulation. The Cartesian representation avoids direct comparison of individual human and robot joint coordinates, but cross-robot generalization is not assumed or evaluated in the present study.

Quantitative motor-imitation studies have also reported group-level differences involving individuals with Autism Spectrum Disorder (ASD). Previous work has identified differences in synchronization, coordination, and motor control during dynamic imitation \cite{Xavier2018}, as well as measurable differences in upper-limb imitation using wearable sensing \cite{Liu2024}. Particularly relevant to robot-guided assessment, Fears et al. used motion capture and conventional DTW to quantify how closely autistic and neurotypical participants reproduced gestures demonstrated by an interactive robot \cite{FEARS2023105987}. Earlier DTW-based studies have likewise examined robot-guided imitation and motor behavior in ASD-related settings \cite{Wijayasinghe2016}. These studies motivate quantitative analysis of imitation behavior across heterogeneous participant groups. The present work, however, evaluates SODTW as an online motion-similarity measure and does not treat the resulting scores as diagnostic markers of ASD.
\vspace{-0.7\baselineskip}
\subsection{Contributions}

The main contributions of this work are:

\begin{enumerate}

\item \textbf{Multi-joint joint-space formulation:}
We formalize JS-SODTW as a weighted four-joint representation for online upper-limb imitation assessment.

\item \textbf{Cartesian-space SODTW:}
We introduce CS-SODTW using normalized shoulder-to-hand trajectories, thereby avoiding direct correspondence between individual human and robot joint coordinates.

\item \textbf{Human-subject evaluation:}
Both formulations are evaluated online with 40 participants performing four robot-guided upper-limb movements. Cohort differences are quantified using multiplicity-corrected statistical comparisons,
confidence intervals, and standardized effect sizes.

\item \textbf{Representation-aware multivariate analysis:}
Exploratory classification, out-of-fold SHAP attribution, and PCA are used to characterize movement-specific information within and across the JS and CS representations.
\end{enumerate}
\vspace{-0.8\baselineskip}
\section{Methodology}
\label{sec:methodology}

\subsection{Participants and Experimental Protocol}
\label{sec:protocol}

A total of 40 participants were included in the study, comprising 30 neurotypical (NT) participants and 10 participants with autism spectrum disorder (ASD). ASD status was reported by the parent or guardian and corresponded to a clinician-confirmed diagnosis. Participants were 7--13 years old overall; mean age was $9.9\pm1.3$ years in the NT cohort and $10.1\pm1.4$ years in the ASD cohort. Demographic characteristics of the analyzed sample are summarized in Table~\ref{tab:demographics}.

% \FloatBarrier
\vspace{-0.4\baselineskip}
\begin{table}[htbp]
\caption{Participant Demographics by Cohort}
\label{tab:demographics}
\centering
\footnotesize
\setlength{\tabcolsep}{4pt}

\begin{tabular}{lcc}
\toprule
Characteristic & NT ($n=30$) & ASD ($n=10$) \\
\midrule

Age, years & $9.9\pm1.3$ (7--13) & $10.1\pm1.4$ (8--12) \\

\addlinespace[2pt]
\multicolumn{3}{l}{\textit{Gender, $n$ (\%)}} \\
\quad Male
& 14 (46.7)
& 8 (80.0) \\

\quad Female
& 15 (50.0)
& 2 (20.0) \\

\quad Non-binary/third gender
& 1 (3.3)
& 0 (0.0) \\

\addlinespace[2pt]
\multicolumn{3}{l}{\textit{Race/ethnicity, $n$ (\%)}} \\

\quad White
& 23 (76.7)
& 6 (60.0) \\

\quad Black/African American
& 0 (0.0)
& 3 (30.0) \\

\quad Asian
& 4 (13.3)
& 1 (10.0) \\

\quad Multiracial/other
& 3 (10.0)
& 0 (0.0) \\

\bottomrule
\end{tabular}

\vspace{2pt}

\begin{minipage}{0.96\columnwidth}
\footnotesize
Age is reported as mean $\pm$ SD (range). Categorical variables are
reported as $n$ (\%).
\end{minipage}

\end{table}

The study protocol was approved by the University of Louisville Institutional Review Board (IRB no. 18.0726). Written informed consent was obtained from the parent or legal guardian of each participant, and assent was obtained from the child participants and documented. Participants were brought to our Social Robotics Laboratory and introduced to the experimental environment and the humanoid robots. The robot was then introduced specifically as the robot used for the imitation experiment. Before recorded trials, the operator demonstrated several nonexperimental robot arm motions to familiarize the participant with the task. Participants were instructed to stand behind a marked floor line facing the robot and to imitate the demonstrated upper-limb motion.

Four movements were evaluated: Hammer, Wave, Front Raise, and Lateral Raise. The movements provided distinct upper-limb trajectories involving different combinations of shoulder and elbow motion. All participants performed the movements in the same fixed order: Hammer, Wave, Front Raise, and Lateral Raise. Zeno's trajectories were preprogrammed and remained fixed during the recorded trials.

For each movement, 10 valid motion cycles were used for participant-level analysis. A one-minute break was provided between consecutive movement types. RGB-D skeleton data were acquired during the movement trials and not during the rest periods. No corrective coaching, movement-quality feedback, or adaptive modification of the robot trajectory was provided during the recorded trials. Incomplete or otherwise invalid motion cycles were excluded from analysis.
\vspace{-0.6\baselineskip}
\subsection{Experimental Setup and Motion Capture}
\label{sec:experimental_setup}

\begin{figure}[t]
    \centering
    \subfloat[]{%
        \includegraphics[width=0.9\linewidth]
        {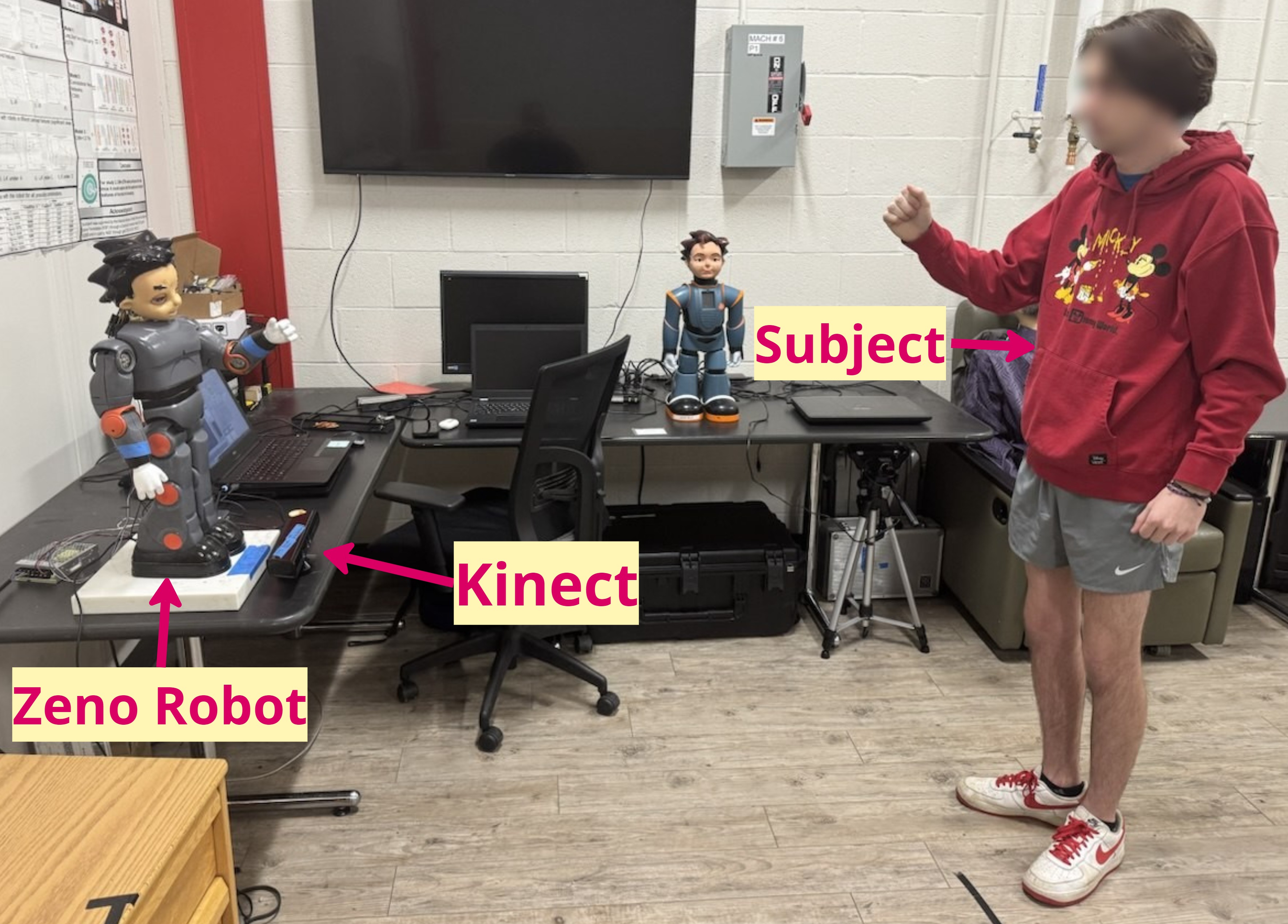}%
    }\\
    \subfloat[]{%
        \includegraphics[width=0.44\linewidth]{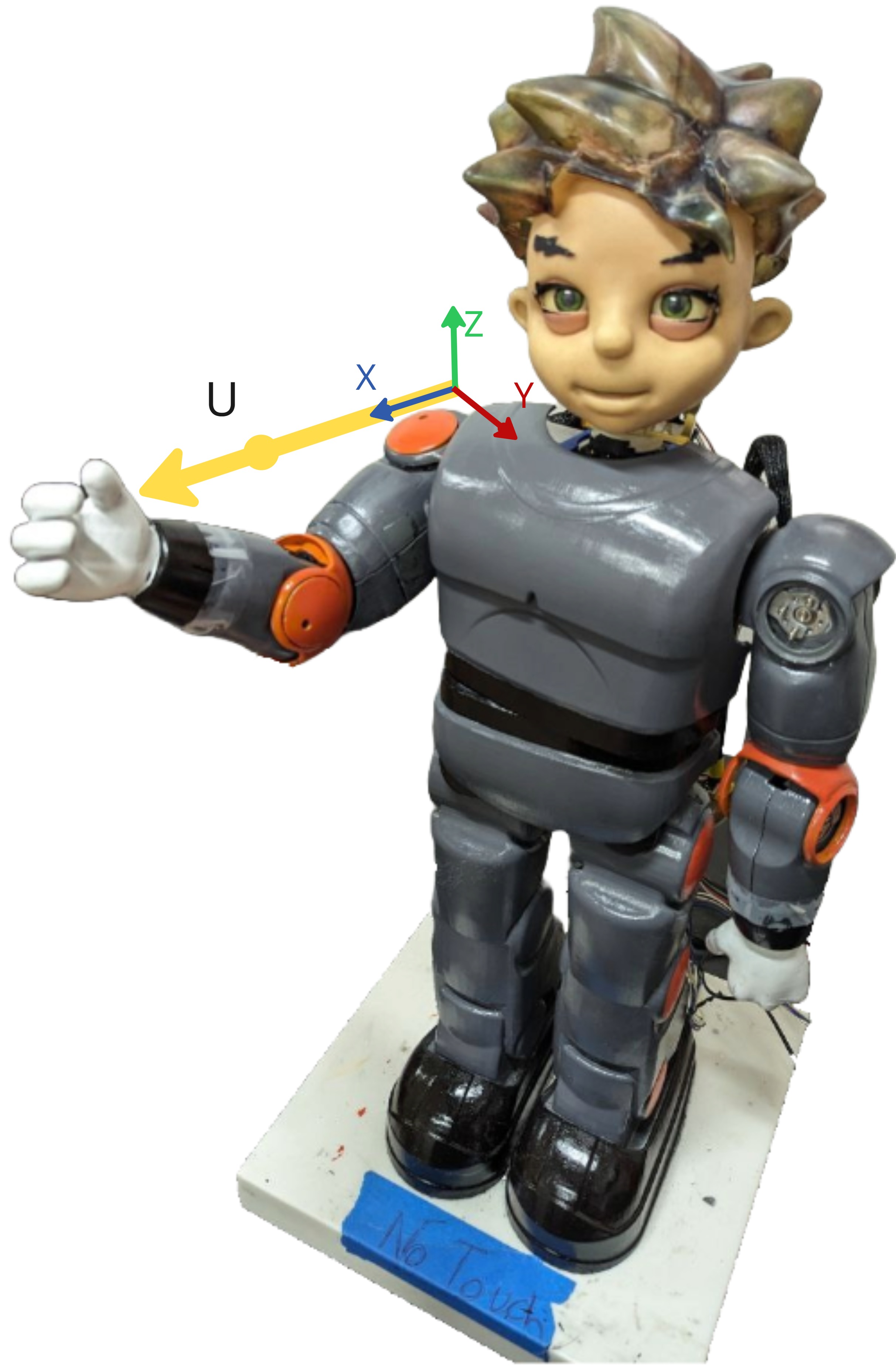}%
    }
    \hspace{3mm}
    \subfloat[]{%
        \includegraphics[width=0.48\linewidth]{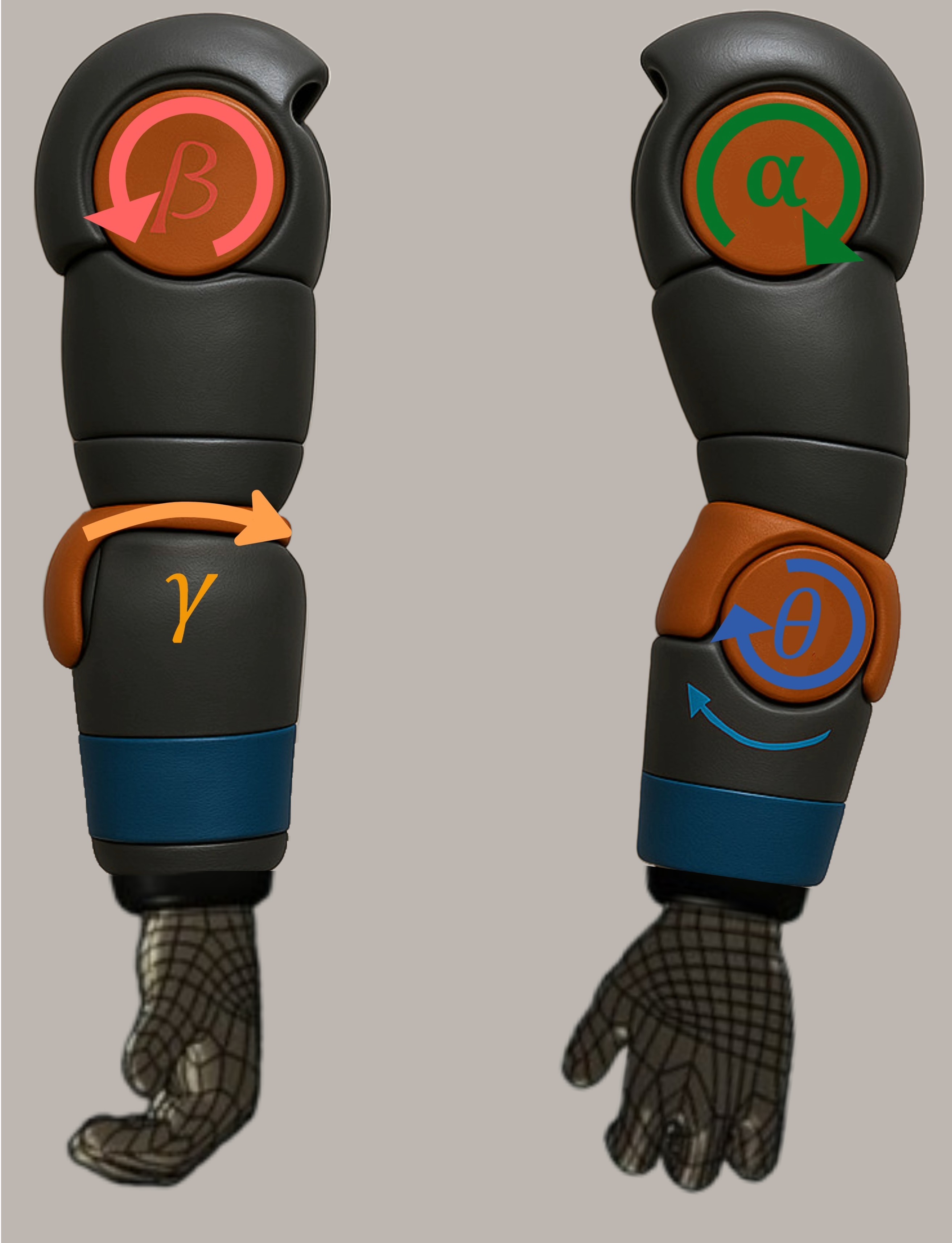}%
    }
    \caption{Experimental system. (a) Experiment setup, including Zeno, the subject, the Kinect v2 sensor,
    and the participant capture region; (b) Zeno humanoid robot;
    (c) four-DOF Zeno arm model.}
    \label{fig:combined}
\end{figure}

The experiment used the Zeno humanoid robot as the movement demonstrator and a Microsoft Kinect v2 RGB-D sensor to record participant upper-body kinematics shown in Figure \ref{fig:combined}. During each recorded trial, Zeno executed a preprogrammed upper-limb trajectory and the participant was instructed to imitate the demonstrated motion while remaining within the designated Kinect capture region.

Zeno's arms have four actuated degrees of freedom each, corresponding approximately to shoulder abduction/adduction, shoulder flexion/extension, elbow flexion/extension, and axial arm rotation. For clarity, the four robot joint coordinates are denoted by $q_{R,1}$--$q_{R,4}$ rather than by the symbols used in the Denavit--Hartenberg convention. The robot joint trajectory is therefore represented as
\vspace{-0.4\baselineskip}
\begin{equation}
\mathbf{q}_{R}(t)
=
\begin{bmatrix}
q_{R,1}(t) &
q_{R,2}(t) &
q_{R,3}(t) &
q_{R,4}(t)
\end{bmatrix}^{T}.
\label{eq:robot_joint_vector}
\end{equation}

Each actuated joint uses a Dynamixel MX-28 actuator from Robotis, Ltd, Seoul, South Korea. The corresponding Denavit--Hartenberg parameters are summarized in Table~\ref{tab:ZenoDH}. The fifth row represents a static frame defining the terminal hand-link length. A closed-form inverse-kinematics solution for this arm model was previously developed in \cite{torres2012implementation,Wijayasinghe2016}. The present analysis considers both the four-dimensional arm joint trajectory and a shoulder-referenced Cartesian representation of the hand trajectory. For the Cartesian-space analysis, Zeno's hand position relative to the shoulder was computed from the robot joint trajectory using forward kinematics based on the arm model in Table~\ref{tab:ZenoDH}.

\begin{table}[t]
\centering
\caption{DH Parameters of Zeno's Arm}
\label{tab:ZenoDH}
\small
\begin{tabular}{ccccc}
\toprule
Joint & $\alpha$ & $a$ & $\theta$ & $d$ \\
\midrule
1 & $90^{\circ}$  & 0 & $\theta_1+90^{\circ}$ & $d_1$ \\
2 & $-90^{\circ}$ & 0 & $\theta_2+90^{\circ}$ & 0 \\
3 & $90^{\circ}$  & 0 & $\theta_3+90^{\circ}$ & $d_3$ \\
4 & $90^{\circ}$  & 0 & $\theta_4-90^{\circ}$ & 0 \\
5 & $0$            & 0 & $-90^{\circ}$          & $d_5$ \\
\bottomrule
\end{tabular}
\end{table}

A LabVIEW-based controller running on the NI myRIO from National Instruments, Austin, Texas, generated the preprogrammed Zeno motion trajectories and acquired robot joint-state information. A supervisory PC handled system initialization, synchronized data acquisition, Kinect processing, and the online trajectory-comparison calculations.

Participant motion was acquired using a Microsoft Kinect for Xbox One (Kinect v2) RGB-D sensor operating at 30~Hz. The Kinect for Windows SDK~2.0 was used to obtain three-dimensional upper-body skeletal joint locations from the streamed depth data. For the joint-space analysis, the Kinect-derived upper-limb joint positions were mapped to a four-degree-of-freedom human arm representation using inverse kinematics. The reconstructed participant joint coordinates were defined to correspond to the same upper-limb motion components represented by the Zeno arm: shoulder abduction/adduction, shoulder flexion/extension, elbow flexion/extension, and axial arm rotation. The participant joint trajectory was therefore represented as
\vspace{-0.4\baselineskip}
\begin{equation}
\mathbf{q}_{H}(t)
=
\begin{bmatrix}
q_{H,1}(t) &
q_{H,2}(t) &
q_{H,3}(t) &
q_{H,4}(t)
\end{bmatrix}^{T},
\label{eq:human_joint_vector}
\end{equation}

where the four coordinates were obtained from the streamed Kinect skeletal measurements through the human-arm inverse-kinematics mapping. These reconstructed joint trajectories provided the participant-side signals used by JS-SODTW. For CS-SODTW, the Kinect shoulder and hand positions were used directly to construct the normalized shoulder-to-hand trajectory described in
Section~\ref{sec:js_cs_sodtw}.
\vspace{-0.8\baselineskip}
\subsection{SODTW-Based Motion Similarity}
\label{sec:sodtw_method}

The objective of the similarity analysis is to quantify trajectory similarity between the preprogrammed robot trajectory and the motion performed by the shbject participant. Both proposed formulations build on dynamic time warping (DTW), which nonlinearly aligns two sampled sequences while allowing local temporal differences.

Let $\mathbf{x}_i\in\mathbb{R}^{p}$ and $\mathbf{y}_j\in\mathbb{R}^{p}$ denote samples from the reference and measured trajectories, respectively, where $i$ and $j$ index samples along the trajectories and $p$ denotes the representation dimension. For CS-SODTW, $p=3$. For JS-SODTW, the same DTW recursion is applied separately to each scalar joint trajectory ($p=1$), and the resulting joint-specific costs are combined as described in Section~\ref{sec:js_cs_sodtw}.
The accumulated DTW cost is defined recursively as
\begin{gather}
D(i,j)
=
\|\mathbf{x}_i-\mathbf{y}_j\|_2
+
\min_{(\alpha,\beta)\in\Delta}
D(i-\alpha,j-\beta),
\label{eq:DTWeq}
\\
\Delta=\{(1,1),(1,0),(0,1)\},
\nonumber
\end{gather}
where

\begin{equation}
\|\mathbf{x}_i-\mathbf{y}_j\|_2
=
\sqrt{
\sum_{k=1}^{p}
(x_{i,k}-y_{j,k})^2
}.
\label{eq:localdistance}
\end{equation}

The recursion is initialized at
$D(1,1)=\|\mathbf{x}_1-\mathbf{y}_1\|_2$,
with invalid predecessor states assigned infinite cost.

The segment-based online dynamic time warping
(SODTW) algorithm \cite{9562110} extended DTW to streamed cyclic motion data by evaluating overlapping temporal segments rather than waiting for a complete unsegmented trajectory. The present work formulates and evaluates two upper-limb SODTW representations: a weighted joint-space formulation (JS-SODTW) and a shoulder-referenced Cartesian-space formulation (CS-SODTW).

The online implementation used a sliding-window segment length of $\mathrm{segLen}=6$ samples and a segment increment of $\mathrm{segInter}=1$ sample. At the Kinect sampling rate of 30~Hz, each segment spanned approximately 0.20~s, and the window advanced by one sample at each update.

Let $c_k^{\mathrm{CS}}$ denote the Cartesian-space DTW cost calculated
for segment $k$ within the current cyclic movement. Once the candidate
segments for the cycle had been evaluated, the minimum-cost segment was identified as

\begin{equation}
k^{\star}
=
\operatorname*{arg\,min}_{k} c_k^{\mathrm{CS}}.
\label{eq:alignment_index}
\end{equation}

\begin{figure*}[t]
    \centering
    \includegraphics[width=0.85\linewidth]
    {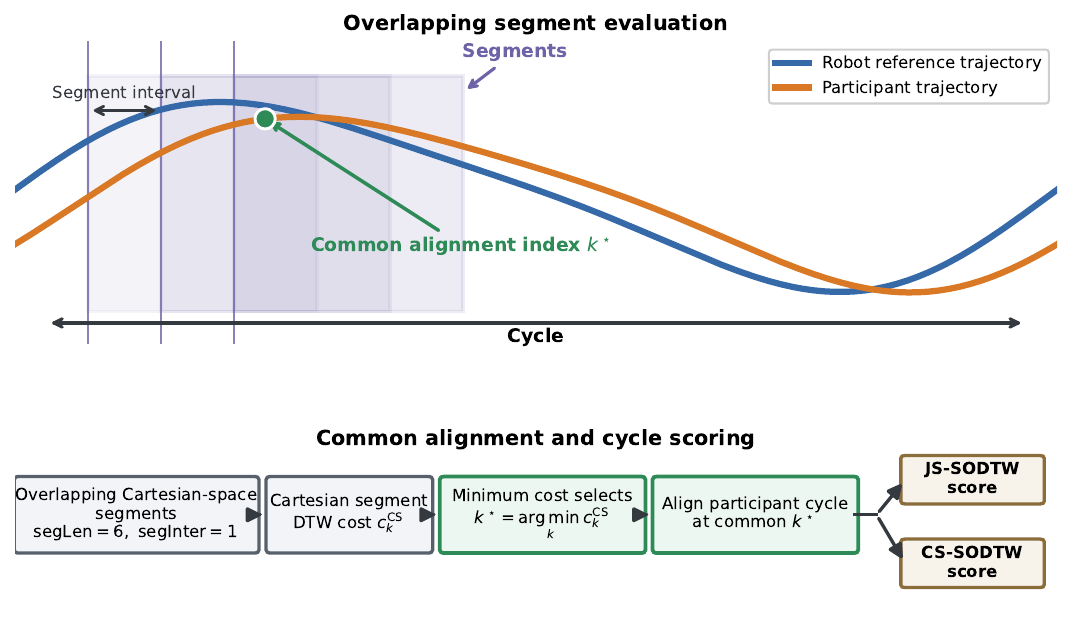}
    \caption{SODTW processing workflow. Streamed robot and participant measurements are evaluated using overlapping six-sample Cartesian-space windows. The minimum Cartesian segment DTW cost defines the common temporal alignment index $k^\star$. The aligned participant cycle is then used to compute the final CS-SODTW and JS-SODTW similarity scores.}
    \label{fig:sodtw}
\end{figure*}

The index $k^{\star}$ defined a common temporal alignment point for the participant trajectory. The participant Cartesian and joint-space trajectories were aligned using this index before calculation of the final cycle-level CS-SODTW and JS-SODTW scores. The alignment index was used only for sequence alignment and was not interpreted as a physiological reaction-time or motor-processing measurement. Figure~\ref{fig:sodtw} summarizes this online algorithm.

\vspace{-0.6\baselineskip}
\subsection{Joint- and Cartesian-Space SODTW}
\label{sec:js_cs_sodtw}

\subsubsection{Joint-Space SODTW}

JS-SODTW compares each robot joint trajectory $q_{R,r}(t)$ with the corresponding inverse-kinematics-derived participant joint trajectory $q_{H,r}(t)$, $r\in\{1,\ldots,4\}$. Let $D_r$ denote the resulting cycle-level SODTW cost for joint $r$. To account for the different ranges traversed by the robot joints during a movement, each joint is weighted according to its reference-trajectory range,
\vspace{-0.2\baselineskip}
\begin{equation}
W_r
=
\max_t q_{R,r}(t)
-
\min_t q_{R,r}(t),
\qquad r=1,\ldots,4.
\label{eq:DTWrange}
\end{equation}

The multi-joint similarity score is then computed as a weighted sum of each joint similarity score
\vspace{-0.4\baselineskip}
\begin{equation}
D_{\mathrm{JS}}
=
\frac{
\sum_{r=1}^{4} W_r D_r
}{
\sum_{r=1}^{4} W_r
}.
\label{eq:DTWwa}
\end{equation}

Thus, JS-SODTW combines the four joint-specific cycle costs while giving greater weight to joints that traverse a larger range in the reference movement. This formulation therefore requires a kinematic mapping between the participant and robot joint coordinates.

\subsubsection{Cartesian-Space SODTW}

CS-SODTW instead represents the arm using a shoulder-to-hand vector.
For either the robot or participant, let
$\mathbf{p}_{S}(t)$ and $\mathbf{p}_{H}(t)$ denote the three-dimensional
shoulder and hand positions. The shoulder-to-hand vector is
\vspace{-0.4\baselineskip}
\begin{equation}
\mathbf{U}(t)
=
\mathbf{p}_{H}(t)-\mathbf{p}_{S}(t).
\label{eq:shoulder_hand_vector}
\end{equation}

To remove dependence on the magnitude of the shoulder-to-hand displacement, this vector is normalized to unit magnitude,

\begin{equation}
\mathbf{u}(t)
=
\frac{\mathbf{U}(t)}
{\|\mathbf{U}(t)\|_2}.
\label{eq:unitV}
\end{equation}

Let $\mathbf{u}_{R}(i)$ and $\mathbf{u}_{H}(j)$ denote the normalized robot and participant vectors at samples $i$ and $j$, respectively.
The Cartesian-space local distance is
\vspace{-0.3\baselineskip}
\begin{equation}
d_{\mathrm{CS}}(i,j)
=
\left\|
\mathbf{u}_{R}(i)-\mathbf{u}_{H}(j)
\right\|_2,
\label{eq:cs_local_distance}
\end{equation}

and the corresponding accumulated DTW cost is
\vspace{-0.3\baselineskip}
\begin{gather}
D_{\mathrm{CS}}(i,j)
=
d_{\mathrm{CS}}(i,j)
+
\min_{(\alpha,\beta)\in\Delta}
D_{\mathrm{CS}}(i-\alpha,j-\beta),
\label{eq:CartDTW}
\\
\Delta=\{(1,1),(1,0),(0,1)\}.
\nonumber
\end{gather}

The final aligned-cycle CS-SODTW cost is obtained from the terminal DTW
state,
\vspace{-0.4\baselineskip}
\begin{equation}
\mathrm{Cost}_{\mathrm{CS}}
=
D_{\mathrm{CS}}(m,n),
\label{eq:DTWwb}
\end{equation}

where $m$ and $n$ are the lengths of the aligned robot and participant sequences, respectively.

Because CS-SODTW compares normalized shoulder-to-hand directions, it reduces dependence on differences in absolute spatial scale and does not require direct correspondence between individual human and robot joint coordinates. This formulation-level property may facilitate application to robots with different arm kinematics; however, cross-robot generalization was not experimentally evaluated in the present study.
\vspace{-0.7\baselineskip}
\subsection{Online Similarity Evaluation}
\label{sec:online_algorithm}

Algorithm~\ref{alg:sodtw} summarizes the online alignment and cycle-level similarity procedure. The temporal alignment index $k^\star$ is determined from the Cartesian-space segment DTW costs and is subsequently applied to both the participant Cartesian and joint-space trajectories before calculation of the final CS-SODTW and JS-SODTW scores.

\begin{algorithm}[t]
\caption{Online SODTW Cycle Evaluation}
\label{alg:sodtw}

\textbf{Input:}
streamed robot and participant measurements,
$\mathrm{segLen}=6$,
$\mathrm{segInter}=1$

\textbf{Output:}
cycle-level CS-SODTW and JS-SODTW scores,
and temporal alignment index $k^\star$

\begin{algorithmic}[1]

\STATE $\mathcal{C}_{\mathrm{CS}}\gets\emptyset$
\STATE $k\gets 1$

\WHILE{current movement cycle is being acquired}

    \IF{$\mathrm{length}(\mathbf{y})\geq
        \mathrm{segLen}$}

        \STATE Extract the most recent
        $\mathrm{segLen}$ samples from the robot and participant buffers

        \STATE Construct the Cartesian shoulder-to-hand
        representations for the current segment

        \STATE
        $c_k^{\mathrm{CS}}
        \gets
        \mathrm{DTW}
        (\mathbf{x}_{k}^{\mathrm{CS}},
         \mathbf{y}_{k}^{\mathrm{CS}})$

        \STATE
        Append $c_k^{\mathrm{CS}}$ to
        $\mathcal{C}_{\mathrm{CS}}$

        \STATE
        Advance the window by
        $\mathrm{segInter}=1$ sample

        \STATE
        $k\gets k+1$

    \ENDIF

\ENDWHILE

\STATE
$k^\star
\gets
\operatorname*{arg\,min}_{k}
\mathcal{C}_{\mathrm{CS}}[k]$

\STATE
Align the participant Cartesian and joint-space
cycle trajectories using $k^\star$

\STATE
Compute the full aligned-cycle CS-SODTW cost

\STATE
Compute the full aligned-cycle JS-SODTW cost

\RETURN
CS-SODTW score, JS-SODTW score, $k^\star$

\end{algorithmic}
\end{algorithm}

The algorithm summarizes the processing logic without assigning physiological meaning to the temporal alignment index. In particular, $k^\star$ is not treated as a direct measurement of reaction time.

\vspace{-0.8\baselineskip}
\subsection{Participant-Level Score Aggregation}
\label{sec:aggregation}

The SODTW algorithm produces one cycle-level similarity score for each valid movement cycle. Statistical analyses were performed at the participant level rather than by treating repeated cycles from the same participant as independent observations.

For participant $i$, movement $m$, representation
$r\in\{\mathrm{JS},\mathrm{CS}\}$, and valid cycle
$c\in\{1,\ldots,10\}$, let $D_{i,m,r,c}$ denote the cycle-level SODTW cost. The participant-level score was

\begin{equation}
\overline{D}_{i,m,r}
=
\frac{1}{10}
\sum_{c=1}^{10}
D_{i,m,r,c}.
\label{eq:participant_mean}
\end{equation}

Accordingly, each participant contributed eight observations to the participant-level dataset: one mean score for each of four movements under each of the two representations. Lower values indicate greater robot--participant trajectory similarity.

\vspace{-0.5\baselineskip}
\subsection{Statistical Analysis}
\label{sec:statistics}

All inferential analyses used the participant-level mean scores in Eq.~\eqref{eq:participant_mean}. Individual movement cycles were not treated as statistically independent samples.

The primary analysis consisted of eight prespecified ASD-versus-NT comparisons corresponding to four movements and two representations. Because the cohort sizes were unequal, Welch independent-samples $t$-tests were used. Family-wise multiplicity across the eight tests was controlled using the Holm procedure. In addition to mean differences and 95\% confidence intervals, standardized cohort differences were reported using Hedges' $g$. Confidence intervals for Hedges' $g$ were estimated using 10,000 stratified percentile-bootstrap resamples.

To account for repeated observations within participants, a secondary random-intercept model was fitted using
\vspace{-0.2\baselineskip}
\begin{equation}
D
\sim
\mathrm{Group}
\times
\mathrm{Motion}
\times
\mathrm{Representation}
+
(1|\mathrm{Participant}).
\label{eq:mixed_model}
\end{equation}

The fixed effects included Group (NT or ASD), Motion (Hammer, Wave, Front Raise, or Lateral Raise), Representation (JS or CS), and all interaction terms. Because the random-intercept fit produced singular-covariance and boundary warnings, representation-dependent effects were additionally evaluated using a generalized estimating equation (GEE) sensitivity analysis. The GEE used a Gaussian family with an identity link, participant-level clustering, an exchangeable working correlation structure, and bias-reduced covariance estimates. Categorical factors were represented using sum-to-zero contrasts, and fixed effects were evaluated using Wald $\chi^2$ tests.

Because JS-SODTW and CS-SODTW operate on different numerical scales, raw score differences between representations were not interpreted quantitatively. Representation-specific cohort effects were therefore examined primarily through the within-representation contrasts and standardized effect sizes.

Exploratory multivariate cohort discrimination was evaluated using three logistic-regression feature sets: the four JS-SODTW features, the four CS-SODTW features, and all eight features combined. Model performance was estimated using 20 repetitions of participant-level stratified fivefold cross-validation. Within each training fold, features were standardized using a StandardScaler fitted exclusively to the training participants. The classifier was an L2-regularized logistic regression model with $C=1.0$, the \texttt{liblinear} solver, balanced class weights, and a maximum of 2000 iterations. The corresponding held-out participants were used only for performance evaluation. ROC-AUC, balanced accuracy, sensitivity, specificity, and F1 score were reported. Statistical evidence for above-chance discrimination was assessed using 499 label permutations.

After classifier performance was established, feature attribution was examined using out-of-fold SHAP values. For every cross-validation fold, the scaler, logistic-regression model, and \texttt{shap.LinearExplainer} background were derived from training participants only, and SHAP values were calculated exclusively for the held-out participants. SHAP values were represented on the additive ASD-class log-odds scale. Feature importance was summarized using the mean absolute held-out SHAP value, while signed SHAP values were used only to describe the direction of contributions within the fitted classifier. SHAP was treated as an exploratory model-attribution analysis and not as a clinical effect-size or causal measure.

Finally, principal component analysis (PCA) was performed separately on the four JS-SODTW variables and the four CS-SODTW variables after feature standardization. PCA did not use cohort labels and was used only to characterize the unsupervised multivariate structure of the two feature spaces. Explained variance and component loadings were reported for each representation.

The classification, SHAP, and PCA analyses were considered exploratory. They were not used to establish ASD diagnosis, clinical screening performance, biomarker validity, or superiority of one SODTW representation over the other.
\section{Results}
\label{sec:results}

\subsection{SODTW Score Distributions and Cohort Comparisons}
\label{sec:cohort_results}

The JS-SODTW and CS-SODTW formulations were implemented in LabVIEW and evaluated online while Kinect v2 measurements were streamed during the recorded imitation trials. For each participant, movement, and representation, the value used for participant-level statistical analysis was the mean SODTW cost across the 10 valid motion cycles. Thus, each of the 40 participants contributed one JS-SODTW and one CS-SODTW score for Hammer, Wave, Front Raise, and Lateral Raise.

\begin{figure*}[t]
    \centering
    \includegraphics[width=0.98\textwidth]
    {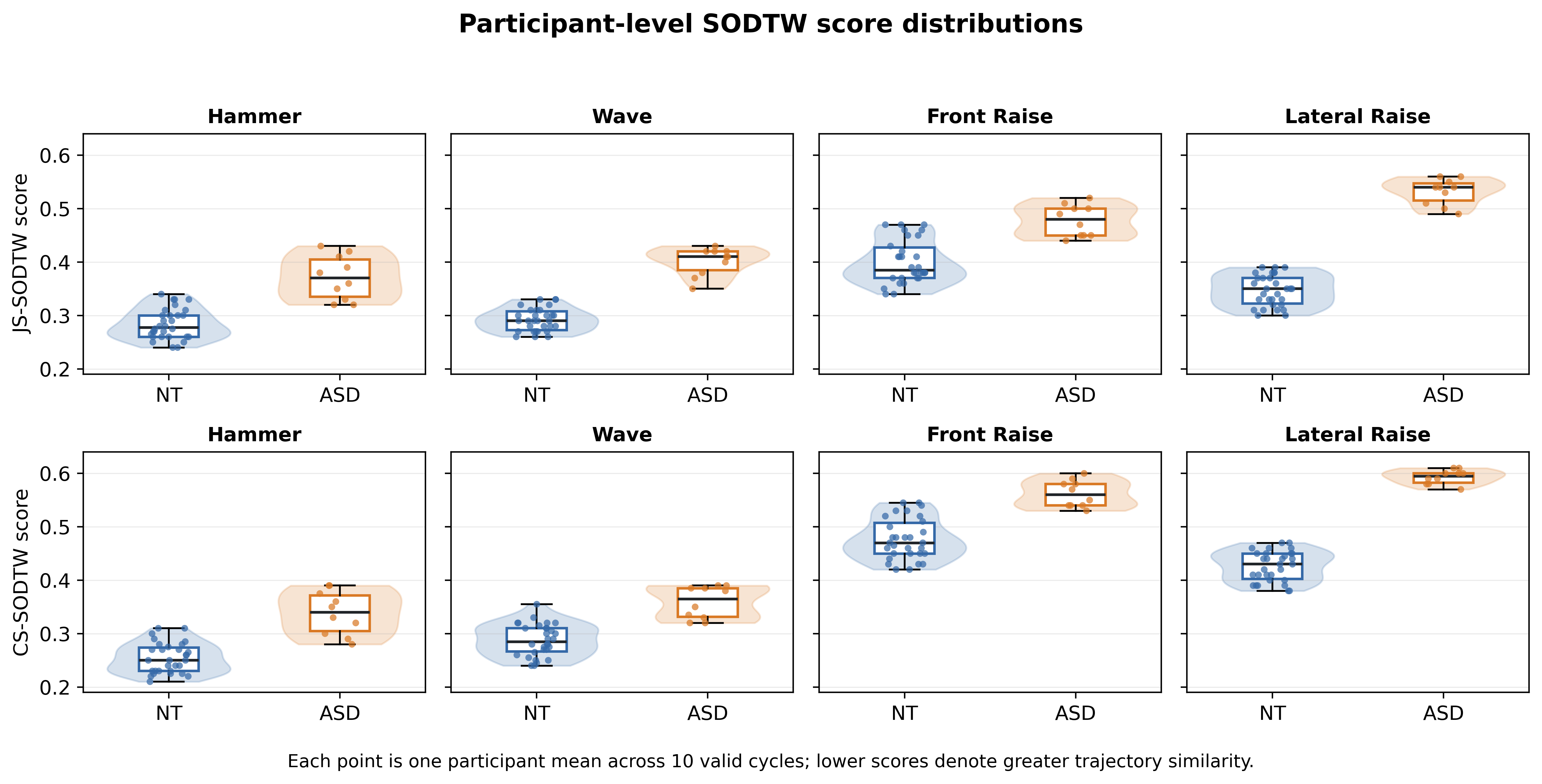}
    \caption{Participant-level JS-SODTW and CS-SODTW score distributions for the four robot-guided imitation movements. Each point represents one participant's mean across 10 valid cycles. Lower SODTW scores indicate greater robot--participant trajectory similarity.}
    \label{fig:distributions}
\end{figure*}

Figure~\ref{fig:distributions} shows the participant-level score distributions for the eight movement--representation combinations. Across the neurotypical (NT) cohort, mean SODTW costs ranged from 0.255 for Hammer-CS to 0.477 for Front Raise-CS, whereas ASD-cohort means ranged from 0.339 for Hammer-CS to 0.593 for Lateral Raise-CS. The ASD-cohort mean was higher than the NT-cohort mean for every movement and both representations. Because larger SODTW costs indicate greater trajectory dissimilarity, these results correspond to lower average robot--participant motion similarity in the ASD cohort across all evaluated conditions.

SODTW score magnitudes also varied across movement types and representations. However, the absolute magnitudes of JS-SODTW and CS-SODTW scores were not interpreted as a common performance scale because the two formulations operate in different dimensional spaces.

The primary analysis directly compared participant-level SODTW scores between the ASD and NT cohorts for each of the four movements and two representations. All eight ASD-versus-NT comparisons remained significant after Holm correction (Table~\ref{tab:contrasts}). Standardized cohort differences were large across all movement--representation combinations, with Hedges' $g$ ranging from 1.99 to 6.48.

\begin{figure*}[t]
    \centering
    \includegraphics[width=0.7\textwidth]
    {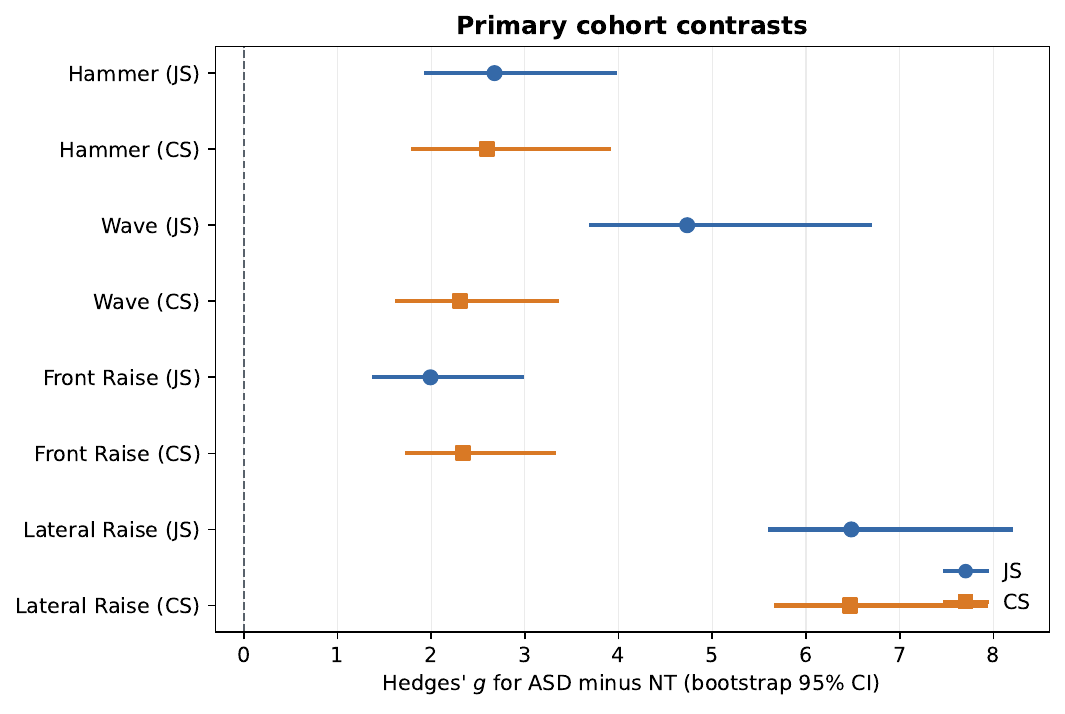}
    \caption{Hedges' $g$ and stratified percentile-bootstrap 95\% confidence intervals for the eight primary ASD-minus-NT comparisons. Positive effect sizes indicate higher SODTW dissimilarity scores in the ASD cohort.}
    \label{fig:effect_sizes}
\end{figure*}

Lateral Raise produced the largest standardized effects in both JS-SODTW ($g=6.48$) and CS-SODTW ($g=6.47$), whereas Front Raise-JS produced the smallest effect ($g=1.99$). Figure~\ref{fig:effect_sizes} summarizes the corresponding effect sizes and 95\% confidence intervals. Overall, substantial cohort-level differences were observed for both representations and all four movements.

\begin{table*}[t]
\caption{Primary Participant-Level Cohort Comparisons}
\label{tab:contrasts}
\centering
\small
\setlength{\tabcolsep}{3.0pt}

\begin{tabular}{llccccc}
\toprule
Movement & Rep. &
NT Mean $\pm$ SD &
ASD Mean $\pm$ SD &
ASD$-$NT (95\% CI) &
Holm $p$ &
Hedges' $g$ (95\% CI) \\
\midrule

Hammer
& JS
& 0.284 $\pm$ 0.028
& 0.371 $\pm$ 0.041
& 0.087 (0.057, 0.118)
& $9.04\times10^{-5}$
& 2.68 (1.95, 3.96) \\

Hammer
& CS
& 0.255 $\pm$ 0.028
& 0.339 $\pm$ 0.041
& 0.084 (0.054, 0.114)
& $9.04\times10^{-5}$
& 2.60 (1.81, 3.89) \\

Wave
& JS
& 0.292 $\pm$ 0.021
& 0.401 $\pm$ 0.026
& 0.109 (0.089, 0.129)
& $1.01\times10^{-7}$
& 4.73 (3.71, 6.68) \\

Wave
& CS
& 0.288 $\pm$ 0.030
& 0.359 $\pm$ 0.030
& 0.071 (0.047, 0.094)
& $3.11\times10^{-5}$
& 2.31 (1.64, 3.34) \\

Front Raise
& JS
& 0.400 $\pm$ 0.041
& 0.478 $\pm$ 0.029
& 0.078 (0.053, 0.102)
& $6.46\times10^{-6}$
& 1.99 (1.39, 2.97) \\

Front Raise
& CS
& 0.477 $\pm$ 0.038
& 0.562 $\pm$ 0.025
& 0.085 (0.063, 0.107)
& $1.21\times10^{-7}$
& 2.34 (1.74, 3.31) \\

Lateral Raise
& JS
& 0.347 $\pm$ 0.029
& 0.532 $\pm$ 0.024
& 0.185 (0.166, 0.205)
& $6.16\times10^{-13}$
& 6.48 (5.62, 8.18) \\

Lateral Raise
& CS
& 0.426 $\pm$ 0.028
& 0.593 $\pm$ 0.013
& 0.167 (0.153, 0.180)
& $4.26\times10^{-22}$
& 6.47 (5.68, 7.92) \\

\bottomrule
\end{tabular}

\vspace{2pt}

\begin{minipage}{0.98\textwidth}
\footnotesize
Positive differences and positive Hedges' $g$ values denote higher SODTW dissimilarity scores in the ASD cohort. Mean-difference intervals are Welch 95\% confidence intervals. Hedges' $g$ intervals are stratified percentile-bootstrap 95\% confidence intervals based on 10,000 resamples. Holm adjustment was performed across all eight prespecified cohort comparisons. Each cell contains one 10-valid-cycle mean per participant (NT $n=30$; ASD $n=10$).
\end{minipage}

\end{table*}

\vspace{-0.9\baselineskip}
\subsection{Motion- and Representation-Dependent Effects}
\label{sec:mixed_results}

Because each participant contributed repeated observations across four movements and two representations, a random-intercept model was used as a secondary analysis. Significant effects of Group, Motion, and Representation were observed, together with significant Group$\times$Motion and Motion$\times$Representation interactions (all $p<0.001$). In contrast, the Group$\times$Representation interaction was not significant ($p=0.0635$), nor was the Group$\times$Motion$\times$Representation interaction ($p=0.117$).

The representation main effect reflects differences in average numerical score magnitude between the two mathematical representations and should not be interpreted as evidence that one formulation provides greater assessment accuracy.

The random-intercept fit generated singular-covariance and boundary warnings. Therefore, the robustness of the representation-dependent findings was additionally evaluated using alternative analyses.

A generalized estimating equation (GEE) sensitivity analysis produced the same qualitative evidence for strong Group and Motion effects but differed from the random-intercept model for representation-dependent interactions. In particular, GEE identified significant Group$\times$Representation ($\chi^2_1=35.33$, $p=2.78\times10^{-9}$) and Group$\times$Motion$\times$Representation ($\chi^2_3=78.59$, $p=6.15\times10^{-17}$) interactions. Thus, inference regarding representation-dependent cohort effects was sensitive to the assumed within-participant covariance model.

\vspace{-0.7\baselineskip}
\subsection{Exploratory Cohort Discrimination and Feature Attribution}
\label{sec:exploratory_results}

The multivariate information contained in the two SODTW representations was next examined using regularized logistic regression. JS-only, CS-only, and combined JS+CS feature sets were evaluated using 20 repetitions of participant-level stratified fivefold cross-validation, with preprocessing performed exclusively within each training fold.

All three feature sets achieved identical internal cross-validation performance, with ROC-AUC, balanced accuracy, sensitivity, specificity, and F1 equal to 1.00 (Table~\ref{tab:classification}). Permutation testing yielded $p=0.002$ for each model.

The strong multivariate separation was also apparent at the individual-feature level. Wave-JS showed nonoverlapping observed ranges between NT (0.26--0.33) and ASD (0.35--0.43) participants. The same was observed for Lateral Raise-JS (NT: 0.30--0.39; ASD: 0.49--0.56) and Lateral Raise-CS (NT: 0.38--0.47; ASD: 0.57--0.61). These results demonstrate strong cohort discrimination within the present dataset.

\begin{table}[b!]
\caption{Exploratory Internal Cohort Discrimination}
\label{tab:classification}
\centering
\small
\setlength{\tabcolsep}{3pt}

\begin{tabular}{lcccccc}
\toprule
Features & AUC & Bal. Acc. & Sens. & Spec. & F1 & Perm. $p$ \\
\midrule

JS (4)
& 1.00
& 1.00
& 1.00
& 1.00
& 1.00
& 0.002 \\

CS (4)
& 1.00
& 1.00
& 1.00
& 1.00
& 1.00
& 0.002 \\

JS+CS (8)
& 1.00
& 1.00
& 1.00
& 1.00
& 1.00
& 0.002 \\

\bottomrule
\end{tabular}

\vspace{2pt}

\begin{minipage}{0.96\columnwidth}
\small
Values are means over 20 repetitions of participant-level stratified fivefold cross-validation. Scaling was fit within each training fold. Permutation tests used 499 permutations. Results reflect internal cohort discrimination and not clinical diagnostic performance.
\end{minipage}

\end{table}

To further characterize the cross-validated classification models, out-of-fold SHAP analysis was performed to identify the movement-specific SODTW features contributing most strongly to the fitted cohort predictions. SHAP values were computed for held-out participants using scaling parameters, logistic-regression models, and explainer backgrounds derived only from the corresponding training folds. The resulting SHAP values therefore represent additive feature contributions to the fitted ASD-class log-odds.

For the JS-only model, Lateral Raise-JS ranked first and Wave-JS second in every complete cross-validation repetition. For the CS-only model, Lateral Raise-CS was the highest-ranked feature, followed by Front Raise-CS, Wave-CS, and Hammer-CS. In the combined model, Lateral Raise-CS, Lateral Raise-JS, and Wave-JS were the three highest-ranked features. These leading rankings were stable across complete cross-validation repetitions, although several middle- and lower-ranked features varied at the individual-fold level.

All standardized logistic-regression coefficients were positive across the fitted folds. Consequently, higher values of every SODTW feature shifted predictions toward the ASD-coded class, consistent with the higher cohort-level SODTW means reported in Table~\ref{tab:contrasts}.

\begin{figure*}[t]
    \centering
    \includegraphics[width=0.99\textwidth]
    {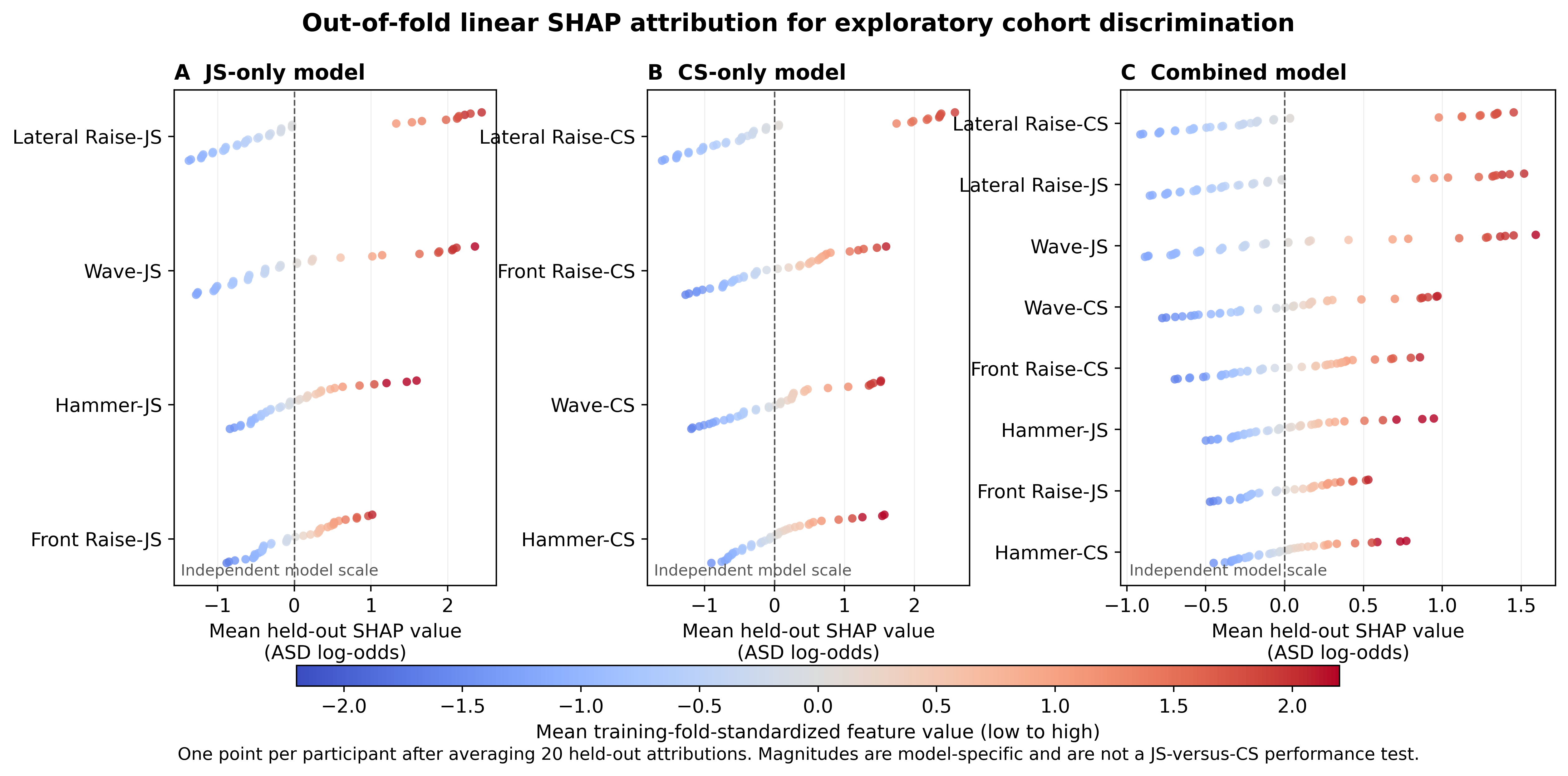}
    \caption{Out-of-fold SHAP feature attribution for exploratory cohort discrimination. (a) JS-only model, (b) CS-only model, and (c) combined JS+CS model. Each point represents one participant after averaging the 20 held-out attributions obtained across repeated cross-validation. SHAP values are additive contributions to the ASD-class log-odds. Feature-attribution magnitudes are model specific and are not a JS-versus-CS performance comparison.}
    \label{fig:shap}
\end{figure*}

Figure~\ref{fig:shap} shows the out-of-fold feature-attribution distributions for the JS-only, CS-only, and combined models. Because all three classifiers exhibited identical predictive performance, differences in SHAP magnitude across independently fitted models were not used to rank JS-SODTW against CS-SODTW.
\vspace{-0.5\baselineskip}

\subsection{Principal Component Analysis}
\label{sec:pca_results}

\begin{figure*}[t]
    \centering
    \begin{minipage}[t]{0.49\textwidth}
        \centering
        \includegraphics[width=\linewidth]{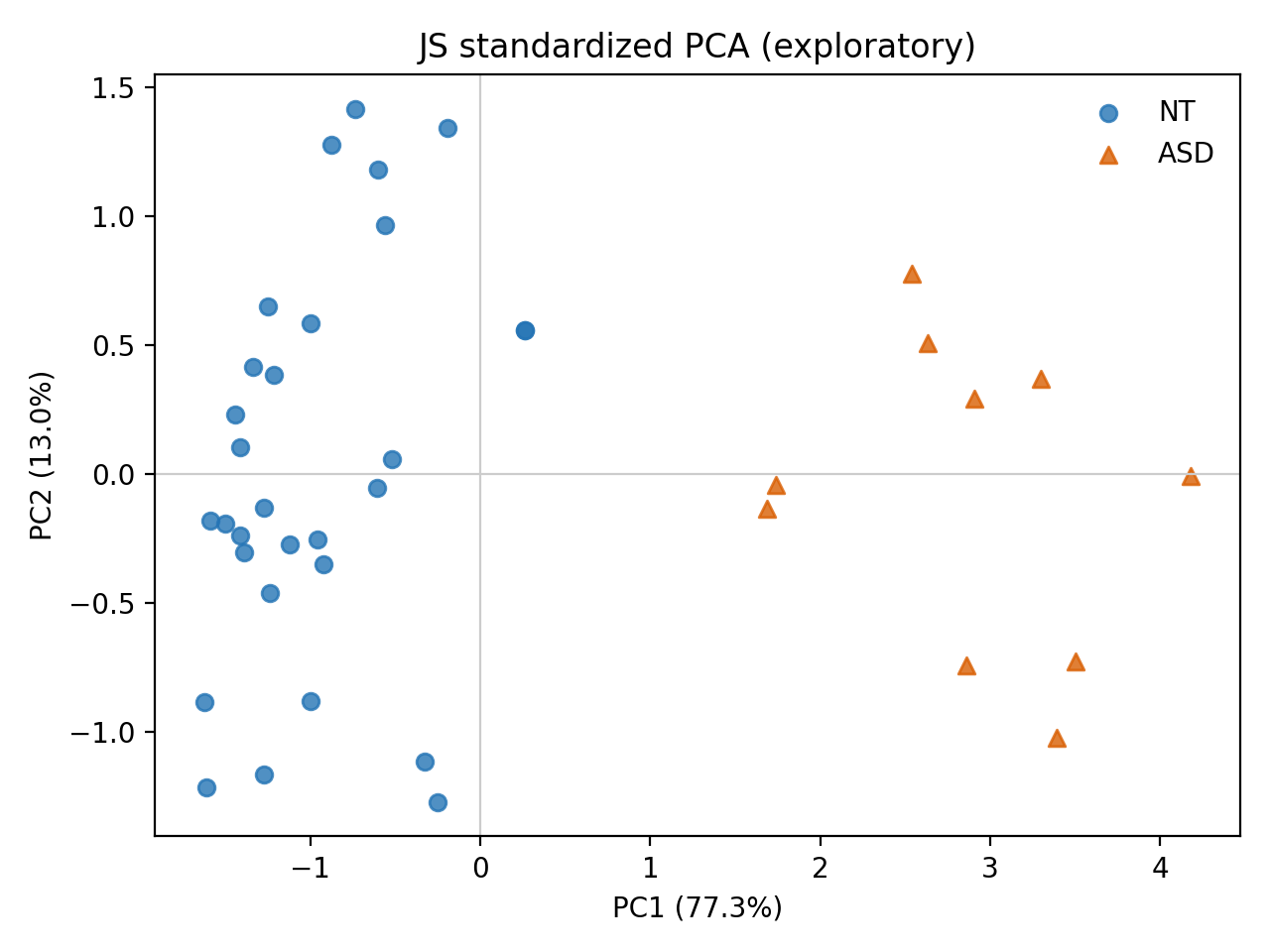}
        \vspace{-1mm}
        \centerline{(a)}
    \end{minipage}
    \hfill
    \begin{minipage}[t]{0.49\textwidth}
        \centering
        \includegraphics[width=\linewidth]{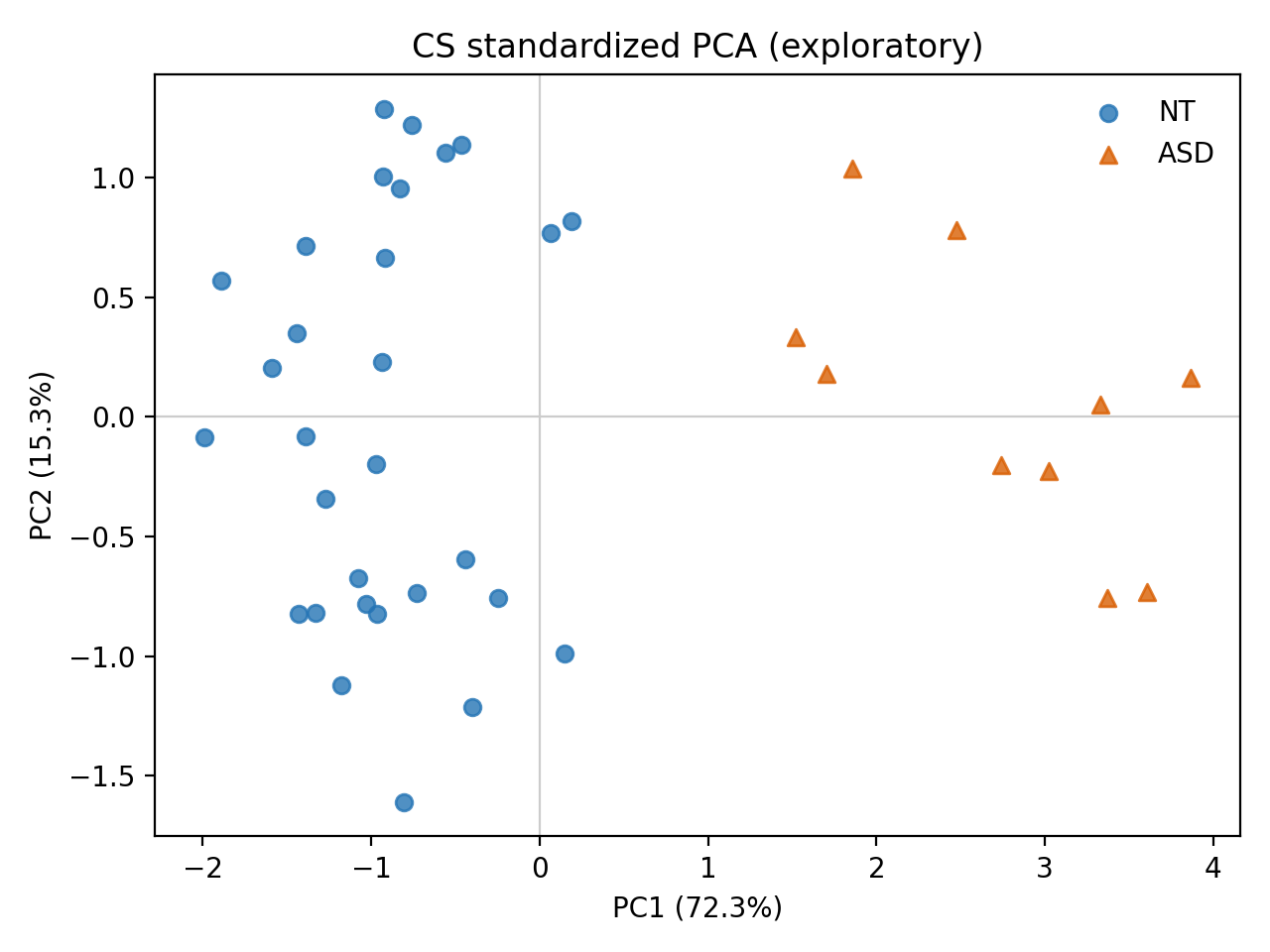}
        \vspace{-1mm}
        \centerline{(b)}
    \end{minipage}
    \caption{Principal component projections of the standardized movement-specific SODTW features. (a) JS-SODTW feature space, for which PC1 explains 77.25\% of total variance; (b) CS-SODTW feature space, for which PC1 explains 72.28\%. PCA was performed independently for the two representations and did not use cohort labels.}
    \label{fig:pca}
\end{figure*}

Principal component analysis (PCA) provided an unsupervised characterization of the four movement-specific features within each representation. After standardization, PC1 explained 77.25\% of the variance for JS-SODTW and 72.28\% for CS-SODTW, while PC2 explained 12.96\% and 15.29\%, respectively. Figure~\ref{fig:pca} shows the corresponding participant projections.

As shown in Table~\ref{tab:pca_loadings}, PC1 loadings were distributed across all four movements in both representations. Lateral Raise had the largest absolute loading in each representation, but the differences among loadings were modest and no single movement dominated PC1. The PCA projections showed visible cohort structure along the dominant feature-space direction for both representations. Because PCA is unsupervised and does not use cohort labels, this analysis is interpreted as characterization of the multivariate score structure rather than classification performance.

\begin{table}[t]
\caption{PC1 Loadings for JS-SODTW and CS-SODTW Features}
\label{tab:pca_loadings}
\centering
\footnotesize
\setlength{\tabcolsep}{5pt}

\begin{tabular}{lcc}
\toprule
Movement & JS-SODTW & CS-SODTW \\
\midrule
Hammer        & 0.494 & 0.518 \\
Wave          & 0.524 & 0.474 \\
Lateral Raise & 0.536 & 0.550 \\
Front Raise   & 0.440 & 0.453 \\
\bottomrule
\end{tabular}

\vspace{2pt}

\begin{minipage}{0.94\columnwidth}
\footnotesize
Features were standardized before PCA.
PC1 explained 77.25\% of standardized variance for JS-SODTW and
72.28\% for CS-SODTW.
\end{minipage}

\end{table}

\vspace{-0.5\baselineskip}
\section{Discussion}
\label{sec:discussion}

\subsection{Main Findings and Representation Effects}

Both JS-SODTW and CS-SODTW showed consistent cohort-level differences across all four movements, with higher mean dissimilarity scores in the ASD cohort for every evaluated condition. The magnitude of the cohort difference varied across movements. Lateral Raise produced the largest standardized differences in both representations, whereas smaller, though still substantial, effects were observed for some other movements. These results indicate that the information captured by SODTW is movement dependent. However, the observed differences should not be interpreted as an objective ranking of movement difficulty because task difficulty was not independently measured.

JS-SODTW and CS-SODTW also provide different representations of the same imitation behavior. JS-SODTW preserves corresponding joint-level motion information, whereas CS-SODTW compares normalized shoulder-to-hand trajectories and therefore does not require direct human--robot joint-coordinate correspondence. This reduced correspondence requirement is an important formulation-level advantage of CS-SODTW. However, because only the Zeno platform was evaluated, cross-robot generalization was not demonstrated. The repeated-measures analyses produced model-dependent representation effects. Therefore, the present data do not support a general claim that either representation provides uniformly greater cohort separation. Rather, the two formulations should be viewed as distinct representations of upper-limb imitation.

\vspace{-0.8\baselineskip}
\subsection{Exploratory Multivariate Findings} The exploratory multivariate analyses showed strong within-sample cohort structure across both representations. However, the small ASD cohort and absence of external validation mean that the classification results should not be interpreted as clinical diagnostic performance or evidence of superior predictive capability for either representation. The SHAP analysis indicated that cohort-associated information was distributed across multiple movement-specific features, with Lateral Raise features contributing prominently in both representations. Similarly, PCA showed that the dominant variance structure was distributed across several movements rather than being determined by a single feature. These analyses therefore support a multivariate interpretation of the SODTW scores while remaining exploratory.
\vspace{-0.8\baselineskip}
\subsection{Limitations and Future Work}

The present analysis characterized cohort-level differences in motion imitation but did not establish the clinical construct represented by those differences. SODTW quantifies trajectory dissimilarity relative to the demonstrated robot motion; it does not directly measure autism severity, motor-planning ability, neurological processing, or a specific clinical impairment. Future studies should examine associations between SODTW scores and independently established clinical or behavioral measures of imitation and motor function.

The study used a single humanoid robot and a single sensing configuration. Although CS-SODTW avoids direct joint-coordinate correspondence and removes shoulder-to-hand displacement magnitude through normalization, the practical advantage of this representation should be evaluated using robots with different kinematic structures and dimensions. Similarly, future work should quantify sensitivity to Kinect tracking uncertainty, occlusion, sensor placement, and alternative pose-estimation systems.

A further direction is to extend the current upper-limb comparison framework to whole-body imitation assessment. This would require incorporating additional body segments and joint groups, including the trunk, lower limbs, and potentially head orientation, into the joint-space and Cartesian-space representations.
\vspace{-0.7\baselineskip}
\section{Conclusion}
\label{sec:conclusion}

This work presented two segment-based online dynamic time warping formulations for quantitative assessment of robot-guided upper-limb imitation. JS-SODTW uses a weighted multi-joint representation, while CS-SODTW evaluates a normalized shoulder-to-hand trajectory and therefore avoids direct correspondence between individual human and robot joint coordinates. Both formulations were implemented online in LabVIEW and evaluated using Kinect v2 measurements from 40 participants performing four upper-limb movements demonstrated by the Zeno humanoid robot.

Participant-level analysis showed higher SODTW dissimilarity scores in the ASD cohort for every evaluated movement and both representations. All eight prespecified cohort contrasts remained significant after Holm correction, with Hedges' $g$ values ranging from 1.99 to 6.48. The relative behavior of JS-SODTW and CS-SODTW depended on movement, and the repeated-measures analyses did not support a general conclusion that either representation provides superior cohort separation.

Exploratory multivariate analyses further showed strong structure in the SODTW feature space. JS-only, CS-only, and combined logistic-regression models produced perfect internal repeated cross-validation performance in the present dataset. Out-of-fold SHAP analysis identified Lateral Raise features as prominent contributors in both representations, while PCA showed that the dominant variance structure was distributed across all four movements. These exploratory findings demonstrate strong within-sample cohort separability but do not establish diagnostic performance, biomarker validity, or clinical importance of individual features.

Overall, the results support JS-SODTW and CS-SODTW as complementary online representations for quantitative assessment of robot-guided upper-limb imitation. JS-SODTW preserves joint-level information, whereas CS-SODTW reduces dependence on direct human--robot joint correspondence. Future work should evaluate larger and independent cohorts, clinically validated motor-imitation measures, multiple robotic platforms, alternative motion-alignment baselines, counterbalanced task protocols, and formal online runtime performance before these metrics are incorporated into adaptive robot-assisted interventions.
\section*{Conflict of Interest}
The authors declare no conflicts of interest.
\vspace{-0.7\baselineskip}
\section*{Acknowledgments}
The authors thank Dr. Gregory Barnes and Grace Kuravackel of the Norton Autism Treatment Center, as well as the staff and students of the Louisville Automation and Robotics Research Institute, for their assistance with participant recruitment and data collection.

\vspace{-0.5\baselineskip}

\bibliographystyle{IEEEtran}
\bibliography{references}

\end{document}